\documentclass{article} % For LaTeX2e
\usepackage{iclr2027_conference,times}

\usepackage{amsmath,amsfonts,bm}

\def\eqref#1{equation~\ref{#1}}
\def\1{\bm{1}}

\DeclareMathAlphabet{\mathsfit}{\encodingdefault}{\sfdefault}{m}{sl}
\SetMathAlphabet{\mathsfit}{bold}{\encodingdefault}{\sfdefault}{bx}{n}

\usepackage{hyperref}
\usepackage{url}
\usepackage{amsmath,amssymb}
\usepackage{booktabs}       % professional-quality tables
\usepackage{amsfonts}       % blackboard math symbols
\usepackage{nicefrac}       % compact symbols for 1/2, etc.
\usepackage{microtype}      % microtypography
\usepackage{xcolor}         % colors
\usepackage{graphicx}
\usepackage{caption}
\usepackage{multirow}
\usepackage{listings}
\usepackage{tabularx}
\usepackage{array}
\usepackage{algorithm}
\usepackage{algpseudocode}
\newcolumntype{Y}{>{\raggedright\arraybackslash}X}
\title{Learning Agentic Vision-Language Game Agents from Trajectory-Derived Supervision}

\author{%
  Jiahao Wu \\
  Tencent \textperiodcentered\ TEG \textperiodcentered\ AIPD \\
  \texttt{aidenjhwu@tencent.com}
  \And
  Zhengcheng Wang \\
  Tencent \textperiodcentered\ TEG \textperiodcentered\ AIPD \\
  \texttt{jensencwang@tencent.com}
  \And
  Xianliang Wang \\
  Tencent \textperiodcentered\ TEG \textperiodcentered\ AIPD \\
  \texttt{lemxlwang@tencent.com}
  \And
  Wei Qiu \\
  Tencent \textperiodcentered\ TEG \textperiodcentered\ AIPD \\
  \texttt{lucasqiu@tencent.com}
  \AND
  Wentao Zhou \\
  Tencent \textperiodcentered\ TEG \textperiodcentered\ AIPD \\
  \texttt{wentaozzhou@tencent.com}
  \And
  Zhe Ni \\
  Tencent \textperiodcentered\ TEG \textperiodcentered\ AIPD \\
  \texttt{zheni@tencent.com}
  \And
  Hanlin Yang \\
  Tencent \textperiodcentered\ TEG \textperiodcentered\ AIPD \\
  \texttt{harinyang@tencent.com}
  \And
  Liwen Zhu \\
  Tencent \textperiodcentered\ TEG \textperiodcentered\ AIPD \\
  \texttt{liwenzhu@tencent.com}
  \AND
  Weiming Liu \\
  Tencent \textperiodcentered\ TEG \textperiodcentered\ AIPD \\
  \texttt{weimingliu@tencent.com}
  \And
  Shuai Li \\
  Shanghai Jiao Tong University \\
  \texttt{shuaili8@sjtu.edu.cn}
  \And
  Haobo Fu \\
  Tencent \textperiodcentered\ TEG \textperiodcentered\ AIPD \\
  \texttt{haobofu@tencent.com}
}

\iclrfinalcopy % Uncomment for camera-ready version, but NOT for submission.
\begin{document}

\maketitle
\lhead{Preprint}

\begin{abstract}
Vision-language game agents are typically trained to predict the next action from gameplay demonstrations in a supervised fine-tuning (SFT) manner. While effective for learning short-horizon behavior, this training view underuses the process structure already present in trajectories, including how plans persist across multiple steps, how actions are carried out under a plan, and how execution outcomes signal when a new plan is needed. Gameplay trajectories contain richer supervision than action labels alone. When organized into plan-conditioned segments, they naturally specify how an agent should form a plan, act under that plan over time, and track whether execution is still aligned with it.  
In this paper, we propose a trajectory-to-process supervision framework for learning plan-act-verify vision-language game agents from gameplay trajectories. Unlike conventional CoT-before-action training, where plans mainly serve as intermediate prefixes for action prediction, our formulation explicitly trains the model to carry out a plan across multiple steps and to generate the next plan when the current one succeeds, fails, or is no longer valid. The resulting agent moves beyond direct acting toward closed-loop gameplay, using trajectory-derived process annotations as supervision for agentic behavior. Across Tetris, Sokoban, and MiniGrid, our method consistently improves over direct action prediction, step-wise plan-as-CoT, and open-loop plan-chunk baselines, and transfers across Qwen3-VL-8B, InternVL3-8B, and Gemma3-12B backbones.
\end{abstract}

\section{Introduction}
Vision-language game agents are often trained by treating gameplay demonstrations as collections of observation-action pairs. This training view can be effective for learning reactive action prediction, and recent vision-language game agents have shown that supervised fine-tuning on gameplay trajectories can produce competent policies \citep{luo2025lumine,chen2025combatvla,wang2025gametars}. However, such a formulation does not fully exploit the sequential structure already present in trajectories. In many games, effective behavior depends not only on selecting an action from the current visual observation, but also on forming and sustaining temporally extended decisions across multiple steps. When trajectories are reduced to isolated observation-action pairs, these longer-horizon dependencies are only weakly reflected in the supervision signal, and the learned policy is optimized primarily for local action prediction.

Existing work addresses this limitation through richer policy supervision or explicit test-time workflows. The former augments action learning with explanations, reasoning traces, or intermediate plans \citep{luo2025lumine,chen2025combatvla,wang2025gametars,zhao2025cotvla}. The latter uses reflection or hierarchical planner-executor pipelines to organize execution \citep{zhang2026gameverse,wang2025openha,sima2025sima2}. However, treating a plan only as a per-step action prefix does not explicitly supervise its execution across subsequent steps \citep{kwok2026cover}. This leaves a complementary training question: how can plan generation, multi-step execution, and plan transitions be learned jointly within a policy from target-game trajectories?

We propose a trajectory-to-process supervision framework that organizes annotated gameplay trajectories into plan-conditioned segments. Each segment links a local plan to the actions executed under it and execution-status labels indicating whether to continue or replan. Joint supervision trains a single vision-language policy to generate plans, execute them across multiple steps, and predict when they should be replaced. Our contribution is to make these relationships explicitly trainable from trajectories, extending supervision beyond isolated action labels or per-step reasoning prefixes. Experiments on Tetris, Sokoban, and MiniGrid show improved task performance over direct action prediction, step-wise plan-as-CoT, and open-loop plan-chunk baselines, together with stronger alignment between generated plans and realized behavior.

\section{Related Work}

\noindent\textbf{Vision-language game agents.}
Recent vision-language game agents have gradually moved beyond direct action prediction by incorporating richer supervision into gameplay learning. Early trajectory-driven agents such as VPT \citep{baker2022vpt} and STEVE-1 \citep{lifshitz2023steve1} showed that gameplay trajectories can support visually grounded behavior and instruction following in Minecraft. Subsequent work has explored staged post-training \citep{li2025jarvis}, explanatory outputs \citep{luo2025lumine,chen2025combatvla}, mixed reasoning-and-action trajectories \citep{wang2025gametars}, and trainable abstract actions \citep{wang2025openha}. 
These methods use additional signals to improve game understanding and action generation.
Recent CoT-VLA methods similarly train models to generate intermediate reasoning before actions \citep{zhao2025cotvla,zhong2026acotvla,wang2026vlathinker}.
Our work is related in that it also starts from gameplay trajectories, but differs by converting their temporal structure into process-level supervision for planning, plan-conditioned execution, and execution-status prediction.

\noindent\textbf{Goal- and subgoal-conditioned imitation learning.}
Our formulation is also related to goal- and subgoal-conditioned imitation learning, where demonstrations are reused to train policies that act toward specified future states or intermediate objectives. Goal-conditioned imitation learning studies how demonstrations can accelerate the learning of policies that reach arbitrary goals, including settings with action-free or suboptimal demonstrations~\citep{ding2019goal}. Hierarchical imitation learning further decomposes long-horizon behavior into high-level subgoal selection and low-level control, reducing exploration and supervision costs in sparse-reward tasks~\citep{le2018hierarchical}. In robotic manipulation, Learning Latent Plans from Play learns reusable latent plans from unsegmented play data and conditions policies on inferred goals and latent plans~\citep{lynch2020learning}, while Relay Policy Learning trains goal-conditioned hierarchical policies from unstructured demonstrations and then improves them with reinforcement learning~\citep{gupta2020relay}. These works show that conditioning imitation policies on goals, subgoals, or latent plans is effective for long-horizon control. Unlike prior goal-conditioned imitation methods that primarily assume a goal or subgoal as an input condition for policy learning, our framework learns a full plan-act-verify process: generating plans, acting under them, and predicting when to replan.

\noindent\textbf{Agentic workflows for long-horizon decision making.}
Another line of work addresses long-horizon decision making with explicit agentic workflows. GameVerse \citep{zhang2026gameverse} studies reflect-and-retry using failed trajectories and tutorial videos as external feedback, while Cradle \citep{tan2024cradle}, Voyager \citep{wang2023voyager}, and DEPS \citep{wang2023deps} organize planning, reflection, skill construction, and execution into multi-stage pipelines. Optimus-2 \citep{li2025optimus2} likewise separates high-level multimodal planning from low-level action generation. These systems highlight the importance of explicit planning and revision during deployment. In contrast, our focus is on how such plan-act-verify behavior can be learned from trajectory-derived supervision within a single trainable vision-language game policy.

\noindent\textbf{Execution monitoring and replanning.}
In embodied control, recent methods have placed increasing emphasis on execution monitoring after planning, especially through progress awareness, recovery, and replanning \citep{ahn2022saycan}. See, Plan, Rewind \citep{dai2026spr} and Agentic Robot \citep{yang2025agenticrobot} make this concern explicit through progress-aware or verifier-driven closed-loop execution, where monitored execution status is used to trigger recovery. PALM \citep{liu2026palm} brings the same concern into policy learning through explicit progress cues, while OneTwoVLA \citep{lin2025onetwovla} and NovaPlan \citep{fu2026novaplan} extend it further to adaptive reasoning, replanning, and recovery as part of the execution process itself. These works show that robust long-horizon behavior requires tracking execution progress rather than only predicting the next action. Our formulation shares this emphasis, but studies it in a different setting: rather than introducing progress tracking or recovery through specialized robotic control designs, we study how gameplay trajectories can be converted into supervision for plan-conditioned execution and execution-status prediction within a single trainable game policy.

\section{Method}
\begin{figure}[t]
    \centering
    \includegraphics[width=0.9\linewidth, trim={2cm 2cm 4.5cm 1.3cm},clip]{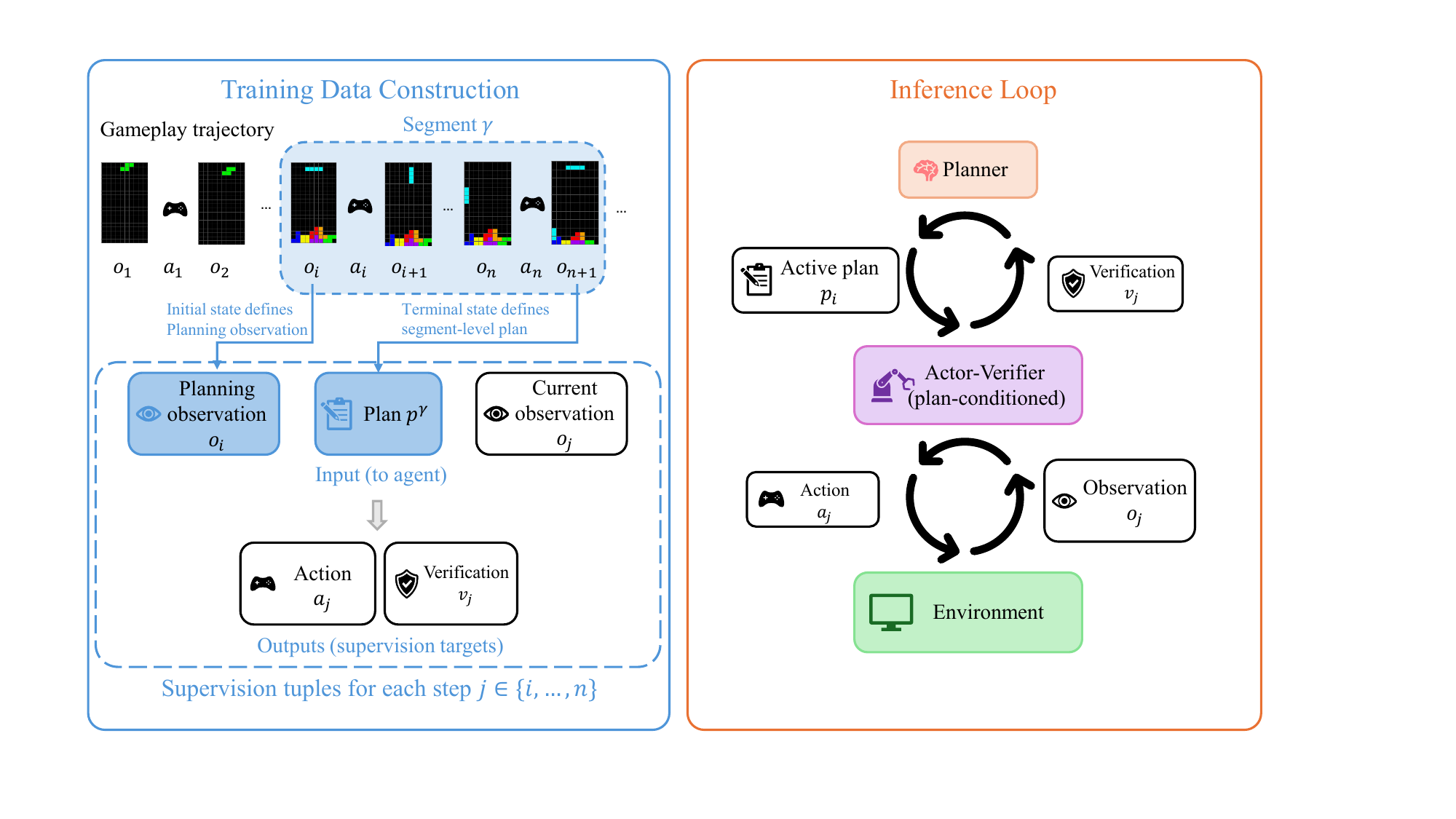}
    \caption{
    Overview of the proposed trajectory-to-process supervision framework. 
    \textbf{Left:} trajectories are segmented into plan-conditioned segments, where the terminal state of a segment defines a segment-level plan that is assigned to all steps in the segment. 
    \textbf{Right:} during online evaluation, the agent acts under an active plan and uses the predicted verification state to decide whether to continue or replan.
    }
    \label{fig:framework}
\end{figure}

In this section, we introduce our trajectory-to-process supervision framework for training agentic vision-language game agents from gameplay trajectories. The central idea is to preserve the temporal structure of gameplay trajectories by representing them as plan-conditioned segments, and to use these segments to construct process-level supervision for planning, acting, and verification. 
During online evaluation, the trained agent maintains an active plan, generates actions conditioned on both the plan and the current observation, and predicts the execution status to decide whether the plan should continue or be replaced. Figure~\ref{fig:framework} illustrates the overall pipeline.

\subsection{Trajectory Segmentation and Label Definitions}
\label{sec:segment_representation}
We first convert each gameplay trajectory into a sequence of local segments and assign supervision labels to each segment. 
Each segment is associated with a segment-level plan, and each step within the segment is paired with a verification label that describes the execution status of the active plan.
The segmentation is based on environment-specific task structure: a segment boundary is placed when the current local objective has been completed or when the trajectory naturally transitions to a new objective. 
These segments serve as the basic units for constructing planning, action-generation, and verification supervision. Consider a gameplay trajectory
\begin{equation}
\tau = (o_1, a_1, o_2, a_2, \dots, o_T, a_T, o_{T+1}),
\end{equation}
where $o_t \in \mathcal{O}$ is a visual observation and $a_t \in \mathcal{A}$ is the action taken at time step $t$. Instead of treating $\tau$ as a collection of independent observation-action pairs, we organize it into an ordered sequence of segments $\tau=(\gamma_1,\gamma_2,\dots,\gamma_K)$.
Each segment $\gamma_k$ spans a contiguous subsequence of the trajectory,
\begin{equation}
\gamma_k = (o_{b_k}, a_{b_k}, o_{b_k+1}, \dots, o_{e_k}, a_{e_k}, o_{e_k+1}),
\end{equation}
and is associated with a segment-level plan $p_k$. The plan specifies the local objective that governs the actions within the segment. In our instantiation, this plan is derived from the terminal state of the segment, but the formulation only requires that each segment be associated with a plan label.

Within each segment, every step is paired with a verification state that describes the execution status of the active plan. We write the step-wise execution under plan $p_k$ as
\begin{equation}
\mathcal{E}_k = \{(o_t, a_t, v_t)\}_{t=b_k}^{e_k},
\end{equation}
where $v_t \in \mathcal{V}=\{\texttt{in-progress}, \texttt{succeeded}, \texttt{failed}, \texttt{incompatible}\}$.
The four states form a compact, control-oriented representation of execution progress. \texttt{in-progress} indicates that, after the proposed action, the local objective remains achievable but is not yet complete; the current plan is retained. \texttt{succeeded} indicates that the proposed action completes the objective, after which the agent replans from the next observation. \texttt{failed} indicates that the proposed action makes the objective no longer achievable as intended; the current control loop executes the action and replans from the resulting observation. In contrast, \texttt{incompatible} indicates that the active plan is already inconsistent with the current observation before execution; the agent discards the generated action and replans from the current observation.

\subsection{Model Inputs, Outputs, and Online Inference}
\label{sec:policy_formulation}
Given the segmented trajectories above, we train a single vision-language model with two prompt formats: a planner prompt and an actor-verifier prompt. 
The planner generates the active plan from a planning observation, while the actor-verifier predicts the action and execution status conditioned on the active plan and the current observation.

At the beginning of a segment, the planner takes the segment-start observation $o_i$ as input and generates a plan
\begin{equation}
p_i = \mathrm{Plan}(o_i).
\label{eq:planner-context}
\end{equation}
The generated plan remains active across subsequent steps unless the predicted verification state indicates that replanning is needed.

Given the planning observation $o_i$, the active plan $p_i$, and the current observation $o_j$ with $i \leq j$, the actor-verifier predicts an execution tuple
\begin{equation}
[s_j, a_j, s_{j+1}, v_j] = \mathrm{Act}(o_i, p_i, o_j).
\label{eq:actor-context}
\end{equation}
Here, $s_j$ is a textual description of the current state, $a_j$ is the action to execute at the current step, $s_{j+1}$ is the predicted next-state description after executing the action, and $v_j$ is the predicted status of the active plan.

\begin{algorithm}[t]
\caption{Plan-act-verify Online Decision Loop}
\label{alg:plan_act_verify}
\begin{algorithmic}[1]
\Require initial observation $o_1$, trained planner $\mathrm{Plan}$, trained actor-verifier $\mathrm{Act}$
\State $t \gets 1$
\State $o_{\mathrm{plan}} \gets o_1$
\State $p \gets \mathrm{Plan}(o_{\mathrm{plan}})$
\While{the episode has not terminated}
    \State $[s_t, a_t, s_{t+1}, v_t] \gets \mathrm{Act}(o_{\mathrm{plan}}, p, o_t)$
    \If{$v_t = \texttt{incompatible}$}
        \State $o_{\mathrm{plan}} \gets o_t$
        \State $p \gets \mathrm{Plan}(o_{\mathrm{plan}})$
        \State \textbf{continue}
    \EndIf
    \State Execute $a_t$ and receive the next observation $o_{t+1}$
    \If{$v_t \in \{\texttt{succeeded}, \texttt{failed}\}$}
        \State $o_{\mathrm{plan}} \gets o_{t+1}$
        \State $p \gets \mathrm{Plan}(o_{\mathrm{plan}})$
    \EndIf
    \State $t \gets t+1$
\EndWhile
\end{algorithmic}
\end{algorithm}

Algorithm~\ref{alg:plan_act_verify} summarizes how the predicted execution status controls plan persistence and replanning during online interaction. 

\subsection{Basic Training Sample Construction}
\label{sec:process_supervision}
We next describe how segmented trajectories are converted into basic supervised training samples for planner learning and actor-verifier learning. Let $\mathcal{G}$ denote the set of segments extracted from gameplay trajectories, and let $\mathcal{G}_{\mathrm{opt}} \subset \mathcal{G}$ denote the subset of optimal-plan segments. Each segment provides supervision for planning, plan-conditioned action generation, and verification.

For an optimal-plan segment $\gamma \in \mathcal{G}_{\mathrm{opt}}$ spanning action steps $i$ through $n$, we derive its plan label $p^\gamma$ from the terminal observation $o_{n+1}$ and construct planner supervision:
\begin{equation}
o_j \rightarrow p^\gamma, \qquad j \in [i,n].
\label{eq:planner-supervision}
\end{equation}
Assigning the same plan label to multiple observations within a segment exposes the planner to different intermediate states that remain consistent with the same local objective.

For action and verification, any segment $\gamma \in \mathcal{G}$ spanning action steps $i$ through $n$ provides step-wise supervision:
\begin{equation}
(o_i, p^\gamma, o_j) \rightarrow (s_j, a_j, s_{j+1}, v_j), \qquad j \in [i,n].
\label{eq:av-supervision}
\end{equation}
Here, the input contains the planning observation $o_i$, the active plan $p^\gamma$, and the current observation $o_j$. The output contains the current state description, the action, the predicted next-state description, and the verification state.

Each trajectory segment provides two basic verification labels: non-terminal steps are labeled $v_j=\texttt{in-progress}$ for $j \in [i,n-1]$, while the terminal step is labeled $v_n=\texttt{succeeded}$.
These samples provide the basic supervision for executing a fixed plan over multiple steps and recognizing when the segment should terminate successfully.

\subsection{Augmented Training Sample Construction}
\label{sec:augmented_supervision}
The basic samples above cover plan generation, normal execution, and successful segment termination. 
However, successful trajectories alone provide limited supervision for how actions should change under different plans, how failed execution should be recognized, and how stale plans should be handled. We further construct augmented training samples.

\noindent\textbf{Alternative-plan supervision.}
To make action generation depend explicitly on the active plan, we construct alternative-plan samples. For a step $j$ in an optimal segment, we replace the original plan $p^\gamma$ with an alternative feasible plan $\tilde{p}_j^\gamma$ and derive the corresponding execution tuple:
\begin{equation}
(o_i, \tilde{p}_j^\gamma, o_j)
\rightarrow
(s_j, \tilde{a}_j^\gamma, \tilde{s}_{j+1}^\gamma, \tilde{v}_j^\gamma),
\label{eq:alternative-plan}
\end{equation}
where $\tilde{v}_j^\gamma=\texttt{in-progress}$. These samples expose the model to cases where the visual observation is unchanged but the active plan differs, requiring the action to change accordingly.

\noindent\textbf{Alternative-action supervision.}
To provide supervision for failed execution, we construct samples by replacing the original action with an alternative action $\bar{a}_j$ under the same plan:
\begin{equation}
(o_i, p^\gamma, o_j)
\rightarrow
(s_j, \bar{a}_j, \bar{s}_{j+1}, \bar{v}_j).
\label{eq:alternative-action}
\end{equation}
We assign $\bar{v}_j=\texttt{failed}$ when the alternative action makes the current plan no longer achievable as intended, or drives the trajectory into an unrecoverable state without replanning. If the alternative action is still recoverable under the active plan, we assign $\bar{v}_j=\texttt{in-progress}$. These samples provide explicit supervision for the execution-status label \texttt{failed}, which is not available from successful segments alone.

\noindent\textbf{Incompatible-plan supervision.}
To provide supervision for stale or mismatched plans, we pair a current observation with a plan inherited from a previous segment:
\begin{equation}
(o_q, p^{\gamma^-}, o_i)
\rightarrow
(s_i, a_i, s_{i+1}, v_i^{\mathrm{inc}}),
\label{eq:incompatible-plan}
\end{equation}
where $v_i^{\mathrm{inc}}=\texttt{incompatible}$. Here, $\gamma^-$ denotes an earlier segment, $p^{\gamma^-}$ is its associated plan, and $o_q$ is the planning observation from which that stale plan was generated. These samples represent cases in which the active plan no longer matches the current observation. They provide supervision for recognizing that execution should not continue under the outdated plan and that replanning should be triggered from the current state.

\subsection{Training Objective and Loss Masking}
\label{sec:training}

The constructed data define two learning problems: planning in Eq.~\ref{eq:planner-context}, and plan-conditioned action generation with verification in Eq.~\ref{eq:actor-context}. We train a single vision-language model to handle both problems using different prompts and a shared parameterization.

Training proceeds in two stages. In the first stage, the model is trained only on planner samples:
\begin{equation}
\mathcal{L}_{\mathrm{plan}}
=
-\sum_{(o,p)\in\mathcal{D}_{\mathrm{plan}}}
\log P_{\theta}(p \mid o).
\label{eq:plan-loss}
\end{equation}
This stage initializes the model for segment-level plan generation.

In the second stage, planner samples are retained while action-verification samples are introduced. Let $\mathcal{D}_{\mathrm{av}}$ denote the union of standard action-verification samples and augmented process-supervision samples. Following prior work on selective loss masking for structured supervision \citep{han2026structured,altinisik2026verify}, we use a token-level mask for action-verification data. For an input-output pair $(x,y)\in\mathcal{D}_{\mathrm{av}}$, the objective is:
\begin{equation}
\mathcal{L}_{\mathrm{av}}
=
-\sum_{(x,y)\in\mathcal{D}_{\mathrm{av}}}
\sum_{\ell} M_{\ell}(y)\,\log P_{\theta}(y_{\ell} \mid x, y_{<\ell}),
\label{eq:av-loss}
\end{equation}
where $M_{\ell}(y)$ is a token-level loss mask. The mask prevents non-target actions in augmented samples from directly supervising the policy action output. For standard execution samples and alternative-plan samples, all output tokens are supervised. For alternative-action samples and incompatible-plan samples, the loss on action tokens is masked, while the losses on state descriptions and verification states remain active. This allows the model to learn failure and incompatibility signals from augmented data without treating the constructed or mismatched actions as desired policy actions.

\section{Game-Specific Instantiations}
% \label{sec:game_instantiation}
% \begin{figure}[t]
%     \centering
%     \begin{minipage}[t]{0.31\linewidth}
%         \centering
%         \includegraphics[height=3.5cm,keepaspectratio]{tetris.png}
%         \vspace{0.2em}
%         \centerline{\small \textbf{(a) Tetris}}
%     \end{minipage}
%     \hfill
%     \begin{minipage}[t]{0.31\linewidth}
%         \centering
%         \includegraphics[height=3.5cm,keepaspectratio]{sokoban.png}
%         \vspace{0.2em}
%         \centerline{\small \textbf{(b) Sokoban}}
%     \end{minipage}
%     \hfill
%     \begin{minipage}[t]{0.31\linewidth}
%         \centering
%         \includegraphics[height=3.5cm,keepaspectratio]{minigrid.png}
%         \vspace{0.2em}
%         \centerline{\small \textbf{(c) MiniGrid}}
%     \end{minipage}
%     \caption{
%     Representative game observations. 
%     In Tetris, the agent places falling tetrominoes to complete and clear rows. 
%     In Sokoban, the agent pushes boxes onto target locations without creating deadlocks. 
%     In MiniGrid, the agent navigates grid worlds with task-relevant objects such as keys, doors, and goals.
%     }
%     \label{fig:game_examples}
% \end{figure}
Our framework requires segment boundaries, plan labels, state descriptions, and verification labels. We instantiate these quantities in each game according to its task structure, using symbolic game states only for automatic data construction. During training and evaluation, the policy receives visual observations and textual prompts as inputs. Additional details are provided in Appendix~\ref{app:exp_details}. 
% Figure~\ref{fig:game_examples} shows representative observations from the three games used in our experiments.

\noindent\textbf{Tetris.}
Each segment covers one falling piece from spawn to landing, with a plan specifying its target landing column and rotation.

\noindent\textbf{Sokoban.}
Trajectories are divided into movement segments between box-pushing events and segments of consecutive pushes. Plans specify a movement destination or a pushing direction and step count.

\noindent\textbf{MiniGrid.}
Each segment includes movement toward a task-relevant action and its execution. Plans specify the destination, facing direction, and action, such as picking up a key, opening a door, or reaching the goal.

These instantiations use concise, fixed-format local plans generated automatically from the trajectories.

\section{Experiments}
\label{sec:experiments}

We evaluate whether trajectory-to-process supervision improves vision-language game agents and whether the learned plan-act-verify process behaves as intended.

\subsection{Experimental Setup}
\label{sec:experimental_setup}
We use Qwen3-VL-8B \citep{bai2025qwen3vl} as the primary backbone family, initialized from the public Qwen3-VL-8B-Instruct checkpoint. Unless otherwise stated, all compared methods use the same training trajectories, train/test split, backbone, and inference setting. Full details on data statistics, training hyperparameters, inference settings, and prompt templates are provided in Appendix~\ref{app:exp_details}.

We compare against three representative training paradigms for vision-language game agents. \textbf{Direct Action} predicts the next action directly from the current visual input, following the standard direct action-prediction paradigm used in models such as OpenVLA \citep{kim2024openvla}, VPT \citep{baker2022vpt}, and STEVE-1 \citep{lifshitz2023steve1}. \textbf{Plan-as-CoT} generates an intermediate plan before each action step and replans at every step, representing reasoning-before-action formulations such as CoT-VLA \citep{zhao2025cotvla}, ACoT-VLA \citep{zhong2026acotvla}, and Lumine \citep{luo2025lumine}. \textbf{Plan-Chunk} first predicts a high-level plan and then executes an action chunk before replanning, following the style adopted in methods such as Optimus-2 \citep{li2025optimus2} and OpenHA \citep{wang2025openha}.

\subsection{Game Performance}
\label{sec:game_performance}

We first evaluate game performance across the three environments. For task performance, Tetris is reported by the average number of cleared lines over 100 episodes, while Sokoban and MiniGrid are reported by success rate over 50 and 100 test maps, respectively. Table~\ref{tab:game-performance-plan} reports the results on Qwen3-VL-8B, including both task performance and plan following. Our method achieves the best task performance on all three environments, reaching 62.42 cleared lines in Tetris, 86\% success on Sokoban, and 98\% success on MiniGrid. Compared with Direct Action, the gains indicate that trajectory-derived process supervision provides useful information beyond local action imitation. Compared with Plan-as-CoT and Plan-Chunk, the results suggest that plans are more effective when their execution and verification are explicitly supervised over time.

\begin{table}[t]
\centering
\small
\caption{
Game performance and plan following on Qwen3-VL-8B. 
For game performance, Tetris reports average cleared lines, while Sokoban and MiniGrid report success rate (\%). 
Plan following is reported as accuracy (\%). Higher is better for all metrics. 
Direct Action has no explicit plan and is therefore not evaluated for plan following.
}
\label{tab:game-performance-plan}
\setlength{\tabcolsep}{4.5pt}
\begin{tabular}{lccc|ccc}
\toprule
\multirow{2}{*}{Method} 
& \multicolumn{3}{c|}{Game Performance} 
& \multicolumn{3}{c}{Plan Following} \\
\cmidrule(lr){2-4} \cmidrule(lr){5-7}
& Tetris & Sokoban & MiniGrid 
& Tetris & Sokoban & MiniGrid \\
\midrule
Direct Action & 17.81 & 64 & 76 & -- & -- & -- \\
Plan-as-CoT   & 47.98 & 54 & 80 & 96.76 & 63.66 & 30.62 \\
Plan-Chunk    & 16.19 & 20 & 91 & 92.16 & 29.67 & 45.45 \\
Ours          & \textbf{62.42} & \textbf{86} & \textbf{98} 
              & \textbf{99.45} & \textbf{98.37} & \textbf{100.00} \\
\bottomrule
\end{tabular}
\end{table}

The comparison with Plan-Chunk further highlights the importance of closed-loop execution. While chunked execution remains competitive on MiniGrid, it performs substantially worse on Tetris and Sokoban, where early errors in an open-loop action sequence can affect later steps. By re-evaluating the current observation under the active plan at every step, our method keeps action generation conditioned on the latest game state.

\subsection{Evaluating Plan Following}
\label{sec:plan_following}

To better understand how different formulations use plans during execution, we evaluate plan following under environment-specific criteria. For our method and Plan-Chunk, a plan is intended to govern a multi-step segment, so we measure whether the realized terminal outcome matches the plan target. For Plan-as-CoT, the plan is regenerated at every step and functions as a step-wise prefix, so we measure whether the action taken at each step is consistent with the current plan.

As shown in Table~\ref{tab:game-performance-plan}, our method achieves the strongest plan following on all three environments. This result indicates that explicit supervision of execution under a plan leads to tighter alignment between plans and behavior than step-wise replanning or open-loop chunk execution.

\subsection{Plan Transition Prediction}
\label{sec:plan_transition}

We further evaluate whether the learned verification states can support plan transitions. Table~\ref{tab:verification-cm} reports the confusion matrix of execution-status prediction on Tetris. The dominant states, \texttt{in-progress} and \texttt{succeeded}, are predicted almost perfectly, indicating that the model can identify when the current plan should continue and when it has been completed. The rarer transition-related states, \texttt{failed} and \texttt{incompatible}, are also recognized with high recall, although a small number of failed cases are confused with \texttt{incompatible}. Overall, these results show that the learned verification signal can support closed-loop decisions about continuing, terminating, or replacing the active plan.

\begin{table}[t]
\centering
\small
\caption{Confusion matrix of execution-status prediction for our method on Tetris.}
\label{tab:verification-cm}
\begin{tabular}{lcccc}
\toprule
Pred.\ $\backslash$ GT & In-progress & Succeeded & Failed & Incompatible \\
\midrule
In-progress  & \textbf{56536} & 10    & 5  & 1 \\
Succeeded    & 0              & \textbf{13994} & 1 & 0 \\
Failed       & 0              & 0     & \textbf{71} & 0 \\
Incompatible & 1              & 0     & 6    & \textbf{16} \\
\bottomrule
\end{tabular}
\end{table}

\subsection{Generalization across Vision-Language Backbones}
\label{sec:backbone_generalization}

To test whether the proposed training formulation is specific to one model family, we further evaluate InternVL3-8B and Gemma3-12B. As shown in Table~\ref{tab:backbone-generalization}, our method consistently improves over Direct Action on both backbones across all three environments. These results suggest that the benefit of trajectory-to-process supervision transfers across different vision-language backbones.

\begin{table}[t]
\centering
\small
\caption{Generalization across vision-language backbones. Tetris is reported as average cleared lines, while Sokoban and MiniGrid are reported as success rate (\%). Higher is better.}
\label{tab:backbone-generalization}
\setlength{\tabcolsep}{5pt}
\begin{tabular}{llccc}
\toprule
Backbone & Method & Tetris & Sokoban & MiniGrid \\
\midrule
\multirow{2}{*}{InternVL3-8B}
& Direct Action & 17.04 & 50 & 85 \\
& Ours          & \textbf{47.26} & \textbf{80} & \textbf{100} \\
\midrule
\multirow{2}{*}{Gemma3-12B}
& Direct Action & 3.94 & 54 & 48 \\
& Ours          & \textbf{6.17} & \textbf{86} & \textbf{99} \\
\bottomrule
\end{tabular}
\end{table}

\begin{table}[!t]
\centering
\small
\caption{Ablation studies on Qwen3-VL-8B. Tetris is reported as average cleared lines, while Sokoban and MiniGrid are reported as success rate (\%). Higher is better. SP: suboptimal-plan supervision; AP: alternative-plan supervision; AA: alternative-action supervision; IP: incompatible-plan supervision.}
\label{tab:ablations}
\setlength{\tabcolsep}{5pt}
\begin{tabular}{lccc}
\toprule
Method & Tetris & Sokoban & MiniGrid \\
\midrule
Ours & \textbf{62.42} & \textbf{86} & \textbf{98} \\
w/o selective masking & 55.58 & 32 & 53 \\
w/o SP \& AP supervision & 52.90 & 48 & 96 \\
w/o AA \& IP supervision & 53.44 & 56 & 97 \\
\bottomrule
\end{tabular}
\end{table}

\subsection{Ablation Studies}
\label{sec:ablations}

\begin{table}[!t]
\centering
\small
\caption{Inference-time replanning interventions on Tetris using the same trained checkpoint. The fixed-period strategy replans every 5 environment steps. Performance is measured by average cleared lines.}
\label{tab:replanning_control}
\begin{tabular}{lc}
\toprule
Replanning strategy & Cleared lines \\
\midrule
Learned verifier-controlled replanning & 62.42 \\
Replan at every step & 55.56 \\
Replan every 5 steps (fixed period) & 5.13 \\
\bottomrule
\end{tabular}
\end{table}

Table~\ref{tab:ablations} reports ablation results on Qwen3-VL-8B. Removing selective loss masking causes clear performance drops, especially on Sokoban and MiniGrid. This indicates that augmented samples are useful only when their non-target actions are prevented from directly entering the policy target. Removing suboptimal-plan and alternative-plan supervision weakens the training signal that ties action selection to the active plan, making it harder for the model to distinguish how execution should vary under different plans. Removing alternative-action and incompatible-plan supervision weakens the model's ability to recognize failed execution and stale plans, both of which are important for triggering replanning.

To isolate the inference-time contribution of the predicted status, we keep the trained checkpoint fixed and compare three replanning strategies on Tetris: the learned verifier-controlled policy, replanning at every environment step, and fixed-period replanning every 5 environment steps. In the two alternative strategies, replanning is scheduled by the prescribed interval rather than by the predicted verification state. Table~\ref{tab:replanning_control} reports the results. Using the learned status to control plan transitions obtains 62.42 cleared lines, compared with 55.56 when replanning at every step and 5.13 when replanning every 5 steps. This intervention evaluates the operational value of using the predicted status to control plan persistence. 

\subsection{Sensitivity to Process Annotations}
\label{sec:annotation_robustness}

\paragraph{Annotation-noise tolerance.}
To examine sensitivity to imperfect process annotations, we replace 10\%, 30\%, and 50\% of the Tetris training data with samples containing random plans/actions. As shown in Table~\ref{tab:annotation_noise}, the resulting scores are 66.61, 65.95, and 54.66 cleared lines, compared with 62.42 using the original data. Under the tested corruption procedure, the scores remain comparable at 10--30\% corruption and decrease at 50\%. These results support tolerance to the annotation noise.

% AUTHOR TO COMPLETE: define the denominator of the corruption rate,
% which plan/action fields are replaced, and whether state/status labels
% are recomputed. Use the actual experiment configuration.

\begin{table}[t]
\centering
\small
\caption{Sensitivity to synthetic training-data corruption on Tetris.}
\label{tab:annotation_noise}
\begin{tabular}{lcccc}
\toprule
Corruption rate & 0\% & 10\% & 30\% & 50\% \\
\midrule
Cleared lines & 62.42 & 66.61 & 65.95 & 54.66 \\
\bottomrule
\end{tabular}
\end{table}

\paragraph{Segmentation sensitivity.}
We also evaluate alternative trajectory segmentations on MiniGrid. In addition to the original task-structured segmentation, we train variants using fixed-length and random segmentation. Both variants achieve 100\% success, compared with 98\% for the original segmentation (Table~\ref{tab:segmentation_robustness}). These results indicate that the formulation does not depend on one exact hand-designed boundary rule in the evaluated MiniGrid setting.

% AUTHOR TO COMPLETE: state the fixed segment length, the random
% segmentation procedure, and how plan labels are assigned after
% resegmentation. These values are not specified in the rebuttal.

\begin{table}[t]
\centering
\small
\caption{Sensitivity to trajectory segmentation on MiniGrid.}
\label{tab:segmentation_robustness}
\begin{tabular}{lc}
\toprule
Segmentation & Success rate (\%) \\
\midrule
Original task-structured & 98 \\
Fixed-length & 100 \\
Random & 100 \\
\bottomrule
\end{tabular}
\end{table}

\section{Conclusion}

We introduced a trajectory-to-process supervision framework that jointly trains planning, plan-conditioned action generation, and execution-status prediction within a single vision-language policy. Experiments on Tetris, Sokoban, and MiniGrid show improved task performance and plan following over direct action prediction, plan-as-CoT, and plan-chunk baselines. Ablations further support the roles of plan-conditioned supervision, verification-controlled replanning, and selective loss masking in learning closed-loop gameplay.

\paragraph{Limitations and Future Work.}
Our current data construction relies on environment-specific solvers, symbolic states, and hand-designed rules. Although the framework can accommodate other sources of process annotations, obtaining reliable labels without these resources remains a challenge. We have not established generalization to human gameplay demonstrations, modern open-ended games, or real-world visual-agent tasks. Richer reasoning-based plans and explicit reflection also remain unevaluated. Future work will explore weaker annotation sources and mechanisms that generate corrective feedback to revise deficient plans or actions.

\section*{AI use statement}

We used generative AI tools to assist with implementing the methods, exploring relevant literature, organizing the manuscript, and editing the English text. The authors reviewed and revised AI-assisted code and manuscript content and take full responsibility for the implementation, reported results, and final manuscript.

\bibliographystyle{iclr2027_conference}
\bibliography{ref}

\appendix
\section{Experimental Details}
\label{app:exp_details}

This appendix provides additional details on the data collection procedure, training configuration, inference protocol, and prompt templates used in our experiments, as well as an online rollout example.

\subsection{Environment and Data Collection}
\label{app:data_collection}

We collect trajectories separately for Tetris, Sokoban, and MiniGrid. In all environments, trajectories are generated by environment-specific solvers and are used to construct planner samples, action-verification samples, and augmented supervision. We use disjoint random seeds for training and evaluation so that the generated game instances do not overlap. Each trajectory contains both visual observations and symbolic game states. Symbolic states are used only for automatic data construction and label generation, including segment boundaries, plan labels, state descriptions, alternative-plan action labels, and verification labels. During model training and evaluation, the policy receives visual observations and textual prompts as inputs.

These environment-specific resources provide a low-cost offline annotation route rather than an architectural requirement of the plan-act-verify policy. The training formulation can also accommodate human gameplay trajectories with suitable process annotations, although obtaining such annotations may require manual effort when symbolic information is unavailable. Our contribution is a visual agent training formulation rather than a general solution to process annotation.

The plan labels used here are concise, fixed-format local subtask specifications, rather than reasoning-rich plans. This format reflects our low-cost annotation strategy, not a restriction of the model interface. When richer annotations are available, a plan may additionally contain a human-annotated or LLM-expanded reasoning prefix before the executable objective, provided that the same representation is supplied to the actor-verifier during execution. The current experiments do not evaluate this extension.

\begin{figure}[t]
    \centering
    \begin{minipage}[t]{0.31\linewidth}
        \centering
        \includegraphics[width=\linewidth]{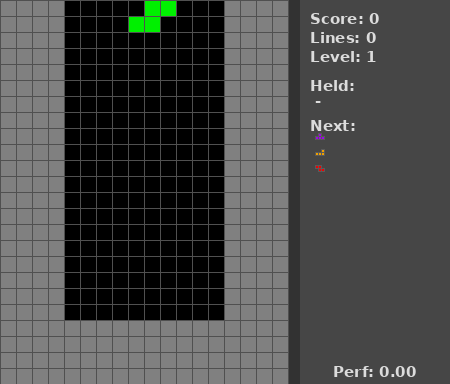}
        \vspace{0.2em}
        \centerline{\small \textbf{(a) Tetris}}
    \end{minipage}
    \hfill
    \begin{minipage}[t]{0.31\linewidth}
        \centering
        \includegraphics[width=\linewidth]{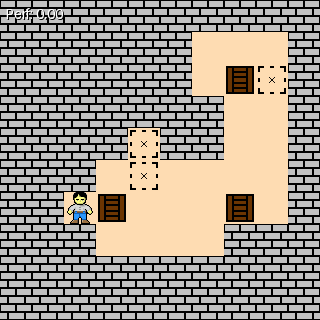}
        \vspace{0.2em}
        \centerline{\small \textbf{(b) Sokoban}}
    \end{minipage}
    \hfill
    \begin{minipage}[t]{0.31\linewidth}
        \centering
        \includegraphics[width=\linewidth]{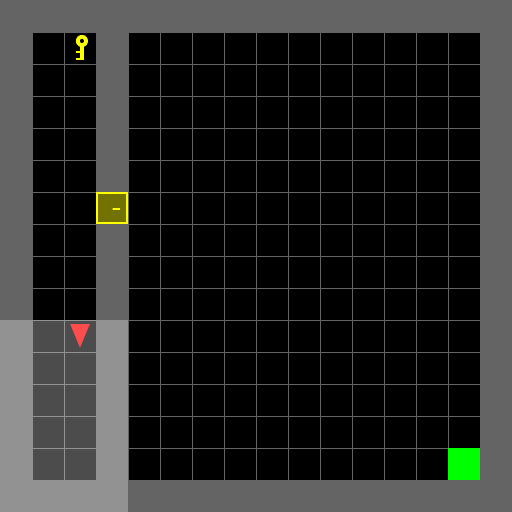}
        \vspace{0.2em}
        \centerline{\small \textbf{(c) MiniGrid}}
    \end{minipage}
    \caption{
    Representative visual observations from the three game environments used in our experiments.
    In Tetris, the agent places falling tetrominoes to clear rows.
    In Sokoban, the agent pushes boxes onto target locations while avoiding deadlocks.
    In MiniGrid, the agent navigates a grid world with task-relevant objects such as keys, doors, and goals.
    These rendered observations are provided to the vision-language policy as visual inputs during training and evaluation.
    }
    \label{fig:env_examples}
\end{figure}

Table~\ref{tab:data_stats} summarizes the trajectory statistics. Figure~\ref{fig:env_examples} shows representative visual observations from the three environments. 

\begin{table}[h]
\centering
\caption{Data collection statistics for the three environments.}
\label{tab:data_stats}
\begin{tabular}{lccc}
\toprule
Environment & Environment source & Expert solver & Number of trajectories \\
\midrule
Tetris & GamingAgent & Heuristic solver & 1774 \\
Sokoban & gym\_sokoban & BFS solver & 1121 \\
MiniGrid & Gymnasium MiniGrid & Rule-based solver & 288 \\
\bottomrule
\end{tabular}
\end{table}

For Sokoban and MiniGrid, movement-related plans are verbalized using coordinates relative to the current player or agent position. When planner supervision is constructed from intermediate observations within the same segment, the underlying segment objective is shared, but its textual coordinate representation is recomputed with respect to the observation used as the planner input. Thus, assigning a segment-level plan to multiple observations should be understood as assigning the same local objective, not necessarily reusing the identical relative-coordinate string across all observations.

For Tetris, we use the game environment implemented in the GamingAgent repository.\footnote{\url{https://github.com/lmgame-org/GamingAgent}} We collect 1774 trajectories using a heuristic solver. Each trajectory starts from a randomly sampled initial state and has a maximum horizon of 100 steps. The 100-step horizon is used only for collecting training trajectories, while evaluation runs for up to 1000 environment steps to measure sustained gameplay. We define each segment as the full execution of one falling piece, from its spawn state to its final landing state. The segment-level plan specifies the target landing column and rotation, while the state description records the current piece position and orientation. For alternative-plan augmentation, we randomly sample a legal landing placement as the alternative plan and derive the corresponding action using the environment transition rules. For alternative-action augmentation, we label the verification state as \texttt{failed} when the alternative action is \texttt{hard\_drop}, since it immediately commits the piece to a landing position and can make the active placement plan unreachable.

For Sokoban, we use the \texttt{gym\_sokoban} package to generate random $10\times10$ maps. We solve the generated maps using breadth-first search (BFS) and collect 1121 expert trajectories. We decompose trajectories into movement segments between box-pushing events and pushing segments that contain consecutive push actions. The segment-level plan specifies either a movement destination or a box-pushing direction together with the required number of pushing steps, while the state description records the player position and relevant box configuration. For alternative-plan augmentation, we randomly sample a legal movement target or a legal box-pushing direction with a step count, and compute the corresponding action using shortest-path search or deterministic transition rules. For alternative-action augmentation, we label the verification state as \texttt{failed} when an alternative action during a movement plan causes a box to move, since it changes the box configuration and invalidates the active movement plan.

For MiniGrid, we use the \texttt{gymnasium} implementation of \texttt{MiniGrid-DoorKey-16x16-v0}. We generate random maps and solve them using a rule-based expert policy, resulting in 288 expert trajectories. We define each segment as the movement leading to a discrete task action and the execution of that action. The segment-level plan specifies the movement destination, facing direction, and task action, such as picking up a key, toggling a door, or reaching the goal. The state description records the agent position and orientation. For alternative-plan augmentation, we randomly sample a legal movement destination, facing direction, and task action when applicable, and derive the corresponding action using the rule-based transition structure. We do not construct \texttt{failed} alternative-action samples for MiniGrid, because the considered actions do not create irreversible plan-breaking states in this environment.

Across all environments, we obtain suboptimal-plan supervision by occasionally replacing the solver's optimal plan with a randomly sampled feasible plan and then rolling out a valid trajectory under that plan. These trajectories provide supervision for execution under weaker but feasible planning decisions. Incompatible-plan samples are constructed by pairing the current observation with a plan from a previous segment whose objective is no longer consistent with the current state. These samples are labeled as \texttt{incompatible} and are used to supervise pre-action replanning.

For Tetris, plan following is correct if the final landing column and rotation match the generated plan.
For Sokoban, it is correct if the agent reaches the planned movement target or completes the planned push direction and step count.
For MiniGrid, it is correct if the agent reaches the planned relative destination with the planned orientation and executes the intended task action.

\paragraph{Training samples and matched-data control.}
The original Tetris baselines use 100,000 image-action samples obtained from 1,774 trajectories. Our method uses 100,000 planner samples and 40,392 actor-verifier samples. Although augmentation can produce additional actor-verifier examples, 40,392 is the number actually used in the reported training run.

To examine whether the improvement can be explained by sample count or planner multi-task training alone, we construct a matched multi-task baseline. It retains the same 100,000 planner samples and replaces the 40,392 actor-verifier samples with 40,392 ordinary image-action samples. Table~\ref{tab:matched_training_samples} reports the resulting performance.

\begin{table}[h]
\centering
\small
\caption{Tetris performance and numbers of training examples. Planner and execution columns count examples in the respective training sets, not cumulative presentations across epochs. The execution examples are ordinary image-action pairs for the first two rows and actor-verifier examples for our method.}
\label{tab:matched_training_samples}
\begin{tabular}{lrrc}
\toprule
Method & Planner & Execution & Cleared lines \\
\midrule
Direct Action & 0 & 100,000 & 17.81 \\
Planner + ordinary action & 100,000 & 40,392 & 24.28 \\
Ours & 100,000 & 40,392 & 62.42 \\
\bottomrule
\end{tabular}
\end{table}

The matched multi-task baseline improves over the original Direct Action baseline but remains below our method. Thus, matching the numbers of planner and execution examples does not remove the performance gap, supporting the value of plan-conditioned execution and verification supervision beyond planner multi-task training alone. 

\subsection{Existing Assets and Licenses}
\label{app:asset_licenses}

We use publicly available environments, software packages, training frameworks, and pretrained vision-language model weights. Table~\ref{tab:asset_licenses} summarizes the existing assets used in our experiments, their usage, and their stated licenses or terms of use. We use these assets according to their respective licenses and terms. We do not redistribute the original environment packages, training framework, or pretrained model weights with this submission.

\begin{table}[h]
\centering
\caption{Existing assets used in our experiments.}
\label{tab:asset_licenses}
\scriptsize
\setlength{\tabcolsep}{3pt}
\renewcommand{\arraystretch}{1.12}
\begin{tabularx}{0.98\linewidth}{
    >{\raggedright\arraybackslash}p{0.17\linewidth}
    >{\raggedright\arraybackslash}p{0.27\linewidth}
    >{\raggedright\arraybackslash}p{0.20\linewidth}
    Y
}
\toprule
Asset & Usage in this work & Creator / owner & License or terms \\
\midrule
GamingAgent / LMGame Bench
& Tetris environment implementation
& lmgame-org
& MIT License \\

gym\_sokoban
& Sokoban environment generation
& Max-Philipp Schrader
& MIT License \\

Gymnasium
& Environment API and interface
& Farama Foundation / OpenAI
& MIT License \\

MiniGrid
& MiniGrid-DoorKey environment
& Farama Foundation
& Apache License 2.0 \\

LLaMA-Factory
& Full fine-tuning framework
& hiyouga / LLaMA-Factory contributors
& Apache-2.0 License \\

Qwen3-VL-8B-Instruct
& Pretrained VLM backbone
& Qwen / Alibaba Cloud
& Apache-2.0 License \\

InternVL3-8B
& Pretrained VLM backbone
& OpenGVLab
& MIT License; Qwen2.5 component under Apache-2.0 \\

Gemma3-12B-IT
& Pretrained VLM backbone
& Google
& Gemma Terms of Use \\
\bottomrule
\end{tabularx}
\end{table}

\subsection{Training Configuration}
\label{app:training_config}

All training stages are performed with full-parameter SFT using LLaMA-Factory\footnote{\url{https://github.com/hiyouga/LLaMA-Factory}}. Before task-specific training, all backbones first undergo a spatial-ability SFT warm-up stage for 1 epoch using synthetic coordinate-QA data. These coordinate-QA tasks are constructed to strengthen the model's understanding of spatial positions and relative coordinates in game images, which is important for interpreting board states, object locations, and movement targets in the evaluated environments.

After the spatial-ability warm-up, we perform task-specific fine-tuning for each method. For our method, training follows the two-stage curriculum described in the main text: the first stage trains the model on planner samples for 3 epochs, and the second stage jointly trains on planner and action-verification samples for 1 epoch. All baseline methods are trained for 3 epochs using their corresponding training data. Unless otherwise stated, all stages use the same optimizer and hyperparameters, as summarized in Table~\ref{tab:training_hparams}.

\begin{table}[h]
\centering
\caption{Training hyperparameters.}
\label{tab:training_hparams}
\begin{tabular}{lc}
\toprule
Hyperparameter & Value \\
\midrule
Training framework & LLaMA-Factory \\
Fine-tuning method & Full-parameter SFT \\
Optimizer & AdamW \\
Learning rate & $1\times10^{-5}$ \\
Spatial warm-up epochs & 1 \\
Task-specific epochs & Ours: 3 planner + 1 joint; baselines: 3 \\
Learning-rate scheduler & Cosine \\
Warmup ratio & 0.1 \\
Batch size & 128 \\
Number of GPUs & 8 \\
Training time & Several hours per training run \\
\bottomrule
\end{tabular}
\end{table}

We use AdamW with a learning rate of $1\times10^{-5}$, cosine learning-rate scheduling, a warmup ratio of 0.1, and a batch size of 128. Training is performed on 8 GPUs and can be completed within several hours for each training run.

\subsection{Inference Configuration}
\label{app:inference_config}

During evaluation, we use the default \texttt{generation\_config} provided by each pretrained backbone for text generation. The model output is parsed according to the required response format in each prompt. For direct-action baselines, we extract the predicted action from the generated response. For plan-as-CoT baselines, we extract both the generated plan and the next action. For plan-chunk baselines, we extract the generated plan and the predicted action sequence. For our method, we extract the current state description, action, predicted future state description, and plan status.

For our method, when the predicted plan status is \texttt{in progress}, the active plan is retained and reused at the next step. When the predicted status is \texttt{succeeded} or \texttt{failed}, a new plan is generated from the next observation. When the predicted status is \texttt{incompatible}, corresponding to the \texttt{incompatible} state in the main paper, the current plan is discarded and a new plan is generated from the current observation before executing further actions.

\subsection{Prompt Templates}
\label{app:prompt_templates}

We provide the prompt templates used for our method and all baselines below. The templates are grouped by environment and method.
The following templates use concise structured plans because these labels can be generated automatically and consistently in the three evaluated environments.

\subsubsection{Tetris Prompts}

\noindent\textbf{Planner prompt.}\par\vspace{0.25em}

\begin{lstlisting}
<image>Analyze this Tetris game state and plan the optimal placement. Tetris Game Mechanics:

1. The game board is a grid where pieces (tetrominoes) fall from the top.
2. Your goal is to clear lines by filling all cells in a row, which removes that row.
3. The game ends if the pieces stack up to the top of the board.

Here is the recommended policy to play the game: Keep the board flat and avoid tall stacks. 
Prefer filling holes and completing lines. Rotate only when it improves fit. 
You should answer with the following format:

Optimal Placement: column [number], row [number], [keep current orientation/rotate left/rotate right/rotate 180 degrees]

The block coordinates is defined as follows:

start from bottom left, start from 1, column defined by leftest unit of the block, row defined by bottom unit of the block.
\end{lstlisting}

\noindent\textbf{Actor-verifier prompt.}\par\vspace{0.25em}

\begin{lstlisting}
<image>Analyze this Tetris game state and output the optimal next move according to the planner generated optimal placement plan, then verify the plan status. Tetris Game Mechanics:

1. The game board is a grid where pieces (tetrominoes) fall from the top.
2. Your goal is to clear lines by filling all cells in a row, which removes that row.
3. The game ends if the pieces stack up to the top of the board.

Available Actions (Format: move: (action_name_from_list, frame_count) where frame_count is 1-10 and action_name_from_list MUST be one of the following exact strings):
- "no_op": Do nothing for this step.
- "left": Move the current piece one cell to the left.
- "right": Move the current piece one cell to the right.
- "rotate_left": Rotate the current piece 90 degrees counter-clockwise.
- "rotate_right": Rotate the current piece 90 degrees clockwise.
- "soft_drop": Move the current piece one cell down.
- "hard_drop": Instantly drop the current piece to its lowest possible position.

Here is the planner observation and its plan:
<image>

Optimal Placement: column [number], row [number], [keep current orientation/rotate left/rotate right/rotate 180 degrees]

The block coordinates is defined as follows:

start from bottom left, start from 1, column defined by leftest unit of the block, row defined by bottom unit of the block.

You should first describe the current position and orientation of the falling block and output an action to move towards the planned optimal placement.
Then describe the future position and orientation of the falling block at the next game state.
Finally you need to analyze whether the plan will be in progress, succeeded, failed or out of date after this action happens.
You should answer with the following format:
Current state: column [number], row [number], orientation [0/1/2/3]
move: (action_name_from_list, frame_count)
Future state: column [number], row [number], orientation [0/1/2/3]
Plan [in progress/succeeded/failed/out of date]
\end{lstlisting}

\noindent\textbf{Direct-action baseline prompt.}\par\vspace{0.25em}

\begin{lstlisting}
<image>Analyze this Tetris game state and plan the optimal next move. Tetris Game Mechanics:

1. The game board is a grid where pieces (tetrominoes) fall from the top.
2. Your goal is to clear lines by filling all cells in a row, which removes that row.
3. The game ends if the pieces stack up to the top of the board.

Available Actions (Format: move: (action_name_from_list, frame_count) where frame_count is 1-10 and action_name_from_list MUST be one of the following exact strings):
- "no_op": Do nothing for this step.
- "left": Move the current piece one cell to the left.
- "right": Move the current piece one cell to the right.
- "rotate_left": Rotate the current piece 90 degrees counter-clockwise.
- "rotate_right": Rotate the current piece 90 degrees clockwise.
- "soft_drop": Move the current piece one cell down.
- "hard_drop": Instantly drop the current piece to its lowest possible position.

Here is the recommended policy to play the game: Keep the board flat and avoid tall stacks. Prefer filling holes and completing lines. Rotate only when it improves fit. Move pieces horizontally to good landing positions. Avoid unnecessary rotations or staying in the center

Format your response exactly as follows:
move: (action_name_from_list, frame_count)
\end{lstlisting}

\noindent\textbf{Plan-as-CoT prompt.}\par\vspace{0.25em}

\begin{lstlisting}
<image>Analyze this Tetris game state, plan the optimal placement, and output the optimal next move. Tetris Game Mechanics:

1. The game board is a grid where pieces (tetrominoes) fall from the top.
2. Your goal is to clear lines by filling all cells in a row, which removes that row.
4. The game ends if the pieces stack up to the top of the board.

Available Actions (Format: move: (action_name_from_list, frame_count) where frame_count is 1-10 and action_name_from_list MUST be one of the following exact strings):
- "no_op": Do nothing for this step.
- "left": Move the current piece one cell to the left.
- "right": Move the current piece one cell to the right.
- "rotate_left": Rotate the current piece 90 degrees counter-clockwise.
- "rotate_right": Rotate the current piece 90 degrees clockwise.
- "soft_drop": Move the current piece one cell down.
- "hard_drop": Instantly drop the current piece to its lowest possible position.

You should answer with the following format:
Optimal Placement: column [number], row [number], [keep current orientation/rotate left/rotate right/rotate 180 degrees]
move: (action_name_from_list, frame_count)

The block coordinates is defined as follows:
start from bottom left, start from 1, column defined by leftest unit of the block, row defined by bottom unit of the block.
\end{lstlisting}

\noindent\textbf{Plan-Chunk prompt.}\par\vspace{0.25em}

\begin{lstlisting}
Analyze this Tetris game state, plan the optimal placement, and output the optimal next move. Tetris Game Mechanics:

1. The game board is a grid where pieces (tetrominoes) fall from the top.
2. Your goal is to clear lines by filling all cells in a row, which removes that row.
4. The game ends if the pieces stack up to the top of the board.

Available Actions (Format: move: action_name_from_list where action_name_from_list MUST be one of the following exact strings):
- "no_op": Do nothing for this step.
- "left": Move the current piece one cell to the left.
- "right": Move the current piece one cell to the right.
- "rotate_left": Rotate the current piece 90 degrees counter-clockwise.
- "rotate_right": Rotate the current piece 90 degrees clockwise.
- "soft_drop": Move the current piece one cell down.
- "hard_drop": Instantly drop the current piece to its lowest possible position.

You should answer with the following format:
Optimal Placement: column [number], row [number], [keep current orientation/rotate left/rotate right/rotate 180 degrees]
move: (action_name_from_list, action_name_from_list, ...)

The block coordinates is defined as follows:
start from bottom left, start from 1, column defined by leftest unit of the block, row defined by bottom unit of the block.

Example answer:
Optimal Placement: column 1, row 1, rotate right
move: (rotate_right, left, left, hard_drop)

Here is the current observation:<image>
\end{lstlisting}

\subsubsection{Sokoban Prompts}

\noindent\textbf{Planner prompt.}\par\vspace{0.25em}

\begin{lstlisting}
<image>
You are an intelligent AI player solving a Sokoban puzzle. 
Your goal is to make strategic moves to push all boxes onto their designated target locations. 
Sokoban Game Quick Guide:

Primary Goal: Push all brown boxes onto all target locations. A box on a target becomes yellow.

Game Mechanics & Action Choice:
- The game is played on a grid using the following characters:
- To push a Box: If the Player is adjacent to a Box AND you want to move that Box, you can use actions:
 "up", "down", "left", "right" against the box to push it.
  The square beyond the box must be an empty Floor or empty Target.
- Player cannot push a Box into a Wall or another Box.
- The game is solved when all boxes are on target locations (all boxes are yellow).

Key Strategies:
1. Box pushing order: Think carefully about which boxes to push first.
2. Avoid deadlocks: Do not push boxes into corners (unless it is a target) or against walls where they cannot be moved out.
3. Player positioning: Position the player to push boxes effectively.

Your response format MUST be the following two types:

Move to the location [Down/Up] [number], [Left/Right] [number] relative to the role.
or
Push [down/up/left/right] for [number] steps.

Example answer:
Move to the location [Down/Up] [number], [Left/Right] [number] relative to the role.
\end{lstlisting}

\noindent\textbf{Actor-verifier prompt.}\par\vspace{0.25em}

\begin{lstlisting}
<image>
You are an intelligent AI player solving a Sokoban puzzle. 
Your goal is to make strategic moves to push all boxes onto their designated target locations. 
Sokoban Game Quick Guide:

Primary Goal: Push all brown boxes onto all target locations. A box on a target becomes yellow.

Game Mechanics & Action Choice:
- The game is played on a grid using the following characters:
- To push a Box: If the Player is adjacent to a Box AND you want to move that Box, you can use actions:
 "up", "down", "left", "right" against the box to push it.
  The square beyond the box must be an empty Floor or empty Target.
- Player cannot push a Box into a Wall or another Box.
- The game is solved when all boxes are on target locations (all boxes are yellow).

Key Strategies:
1. Box pushing order: Think carefully about which boxes to push first.
2. Avoid deadlocks: Do not push boxes into corners (unless it is a target) or against walls where they cannot be moved out.
3. Player positioning: Position the player to push boxes effectively.

Here is the planner observation and its plan:
<image>

<place_holder_for_plan>

You should first describe the current position of the role, and output an action to achieve the plan.
Then describe the future position of the role at the next game state.
Finally you need to analyze whether the plan will be in progress, succeeded or failed after this action happens, or the plan is out-of-date.

Your response format MUST be:
Current role location: [Down/Up] [number], [Left/Right] [number] relative to the role position in plan image.
Move: [up/down/left/right]
Future role location: [Down/Up] [number], [Left/Right] [number] relative to the role position in plan image.
Plan [in progress/succeeded/failed/out of date]
\end{lstlisting}

\noindent\textbf{Direct-action baseline prompt.}\par\vspace{0.25em}

\begin{lstlisting}
<image>
You are an intelligent AI player solving a Sokoban puzzle. 
Your goal is to make strategic moves to push all boxes onto their designated target locations. 
Sokoban Game Quick Guide:

Primary Goal: Push all brown boxes onto all target locations. A box on a target becomes yellow.

Game Mechanics & Action Choice:
- The game is played on a grid using the following characters:
- To push a Box: If the Player is adjacent to a Box AND you want to move that Box, you can use actions:
 "up", "down", "left", "right" against the box to push it.
  The square beyond the box must be an empty Floor or empty Target.
- Player cannot push a Box into a Wall or another Box.
- The game is solved when all boxes are on target locations (all boxes are yellow).

Key Strategies:
1. Box pushing order: Think carefully about which boxes to push first.
2. Avoid deadlocks: Do not push boxes into corners (unless it is a target) or against walls where they cannot be moved out.
3. Player positioning: Position the player to push boxes effectively.

Your response format MUST be:
Move: [up/down/left/right]

Example answer:
Move: up
\end{lstlisting}

\noindent\textbf{Plan-as-CoT prompt.}\par\vspace{0.25em}

\begin{lstlisting}
You are an intelligent AI player solving a Sokoban puzzle. 
Your goal is to make strategic moves to push all boxes onto their designated target locations. 
Sokoban Game Quick Guide:

Primary Goal: Push all brown boxes onto all target locations. A box on a target becomes yellow.

Game Mechanics & Action Choice:
- The game is played on a grid using the following characters:
- To push a Box: If the Player is adjacent to a Box AND you want to move that Box, you can use actions:
 "up", "down", "left", "right" against the box to push it.
  The square beyond the box must be an empty Floor or empty Target.
- Player cannot push a Box into a Wall or another Box.
- The game is solved when all boxes are on target locations (all boxes are yellow).

Key Strategies:
1. Box pushing order: Think carefully about which boxes to push first.
2. Avoid deadlocks: Do not push boxes into corners (unless it is a target) or against walls where they cannot be moved out.
3. Player positioning: Position the player to push boxes effectively.

You should first give a plan, including the following two types:
Move to the location [Down/Up] [number], [Left/Right] [number] relative to the role.
or
Push [down/up/left/right] for [number] steps.

Then you should output an action to move or push box towards the planned position.

Your response format MUST be:
Plan: [plan]
Move: [up/down/left/right]

Example answer:
Plan: Move to the location Down 3, Left 4 relative to the role.
Move: down

here is the current observation:<image>
\end{lstlisting}

\noindent\textbf{Plan-Chunk baseline prompt.}\par\vspace{0.25em}

\begin{lstlisting}
You are an intelligent AI player solving a Sokoban puzzle. 
Your goal is to make strategic moves to push all boxes onto their designated target locations. 
Sokoban Game Quick Guide:

Primary Goal: Push all brown boxes onto all target locations. A box on a target becomes yellow.

Game Mechanics & Action Choice:
- The game is played on a grid using the following characters:
- To push a Box: If the Player is adjacent to a Box AND you want to move that Box, you can use actions:
 "up", "down", "left", "right" against the box to push it.
  The square beyond the box must be an empty Floor or empty Target.
- Player cannot push a Box into a Wall or another Box.
- The game is solved when all boxes are on target locations (all boxes are yellow).

Key Strategies:
1. Box pushing order: Think carefully about which boxes to push first.
2. Avoid deadlocks: Do not push boxes into corners (unless it is a target) or against walls where they cannot be moved out.
3. Player positioning: Position the player to push boxes effectively.

You should first give a plan, including the following two types:
Move to the location [Down/Up] [number], [Left/Right] [number] relative to the role.
or
Push [down/up/left/right] for [number] steps.

Then you should output an action chunk to move or push box towards the planned position.

Your response format MUST be:
Plan: [plan]
Move: ([up/down/left/right], [up/down/left/right], ...)

Example answer:
Plan: Move to the location Down 3, Left 4 relative to the role.
Move: (down, down, down, left, left, left, left)

Here is the current observation:<image>
\end{lstlisting}

\subsubsection{MiniGrid Prompts}

\noindent\textbf{Planner prompt.}\par\vspace{0.25em}

\begin{lstlisting}
<image>
You are controlling an agent in MiniGrid. The goal is to reach the green goal tile while avoiding walls and lava.
Some maps require picking up a key and toggling a door before reaching the goal.
The agent need to stand at the neighbor cell of the key/door and face to it to pickup/toggle it.
Analyze the current observation and output a short plan line with this exact format:

Plan: Go to [Down/Up] [number], [Left/Right] [number] relative to the agent; heading [north/east/south/west]; [pickup/toggle/arrive]

Example:
Plan: Go to Down 2, Left 3 relative to the agent; heading east; pickup
\end{lstlisting}

\noindent\textbf{Actor-verifier prompt.}\par\vspace{0.25em}

\begin{lstlisting}
You are controlling an agent in MiniGrid. The goal is to reach the green goal tile while avoiding walls and lava.
Some maps require picking up a key and toggling a door before reaching the goal.
Allowed actions are: left, right, forward, pickup, toggle.
"left" and "right" make your orientation rotate, "forward" makes you go forward a cell along current orientation,
"pickup" pickups the key next to the agent in current orientation,
"toggle" opens the door next to the agent in current orientation.

Planner observation and plan:
<image>
{plan_line}

You need to analyze the current state first, then output the current action according to the plan, then predict the future state and plan status.

Your response format MUST be:
Current agent location: [Down/Up] [number], [Left/Right] [number] relative to the planner-image agent position
Current orientation: [north/east/south/west]
Move: [left/right/forward/pickup/toggle]
Future agent location: [Down/Up] [number], [Left/Right] [number] relative to the planner-image agent position
Future orientation: [north/east/south/west]
Plan [in progress/succeeded/out of date]

Here is the current observation:
<image>
\end{lstlisting}

\noindent\textbf{Direct-action baseline prompt.}\par\vspace{0.25em}

\begin{lstlisting}
<image>
You are controlling an agent in MiniGrid.
Goal: reach the green goal tile while avoiding walls and lava.
Some maps require picking up a key and toggling a door before reaching the goal.
The agent need to stand at the neighbor cell of the key/door and face to it to pickup/toggle it.
Allowed actions: left, right, forward, pickup, toggle.

Your response format MUST be:
Move: [left/right/forward/pickup/toggle]

Example answer:
Move: forward
\end{lstlisting}

\noindent\textbf{Plan-as-CoT prompt.}\par\vspace{0.25em}

\begin{lstlisting}
<image>
You are controlling an agent in MiniGrid. The goal is to reach the green goal tile while avoiding walls and lava.
Some maps require picking up a key and toggling a door before reaching the goal.
The agent need to stand at the neighbor cell of the key/door and face to it to pickup/toggle it.
Allowed actions are: left, right, forward, pickup, toggle.
"left" and "right" make your orientation rotate, "forward" makes you go forward a cell along current orientation,
"pickup" pickups the key next to the agent in current orientation,
"toggle" opens the door next to the agent in current orientation.

Analyze the current observation, output a short plan line and an action.

Answer format:
Plan: Go to [Down/Up] [number], [Left/Right] [number] relative to the agent; heading [north/east/south/west]; [pickup/toggle/arrive]
Move: [left/right/forward/pickup/toggle]

Example:
Plan: Go to Down 2, Left 3 relative to the agent; heading east; pickup
Move: forward
\end{lstlisting}

\noindent\textbf{Plan-Chunk prompt.}\par\vspace{0.25em}

\begin{lstlisting}
<image>
You are controlling an agent in MiniGrid. The goal is to reach the green goal tile while avoiding walls and lava.
Some maps require picking up a key and toggling a door before reaching the goal.
The agent need to stand at the neighbor cell of the key/door and face to it to pickup/toggle it.
Allowed actions are: left, right, forward, pickup, toggle.
"left" and "right" make your orientation rotate, "forward" makes you go forward a cell along current orientation,
"pickup" pickups the key next to the agent in current orientation,
"toggle" opens the door next to the agent in current orientation.

Analyze the current observation, output a short plan line and an action list.

Answer format:
Plan: Go to [Down/Up] [number], [Left/Right] [number] relative to the agent; heading [north/east/south/west]; [pickup/toggle/arrive]
Move: ([left/right/forward/pickup/toggle], [left/right/forward/pickup/toggle], ...)

Example:
Plan: Go to Down 2, Left 3 relative to the agent; heading east; pickup
Move: (forward, forward, right, forward, forward, forward, pickup)
\end{lstlisting}

\subsection{Qualitative Online Interaction}
The following Tetris example is drawn from an actual online rollout.

\paragraph{Frame 16.}
Observe the image from the Tetris environment.
\begin{center}
\begin{minipage}{\linewidth}
\centering
\includegraphics[width=0.72\linewidth,height=0.24\textheight,keepaspectratio]{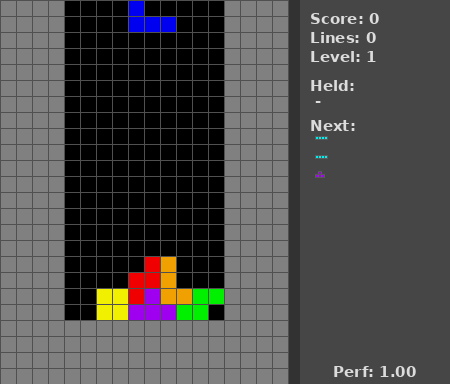}
\captionof*{figure}{frame 16}
\end{minipage}
\end{center}

% Source: base_module_planner_actor_verifier_io.jsonl, line 38; frame 16.

\noindent\textbf{Build planner prompt:}
\begin{lstlisting}
<image tokens of frame 16>Analyze this Tetris game state and plan the optimal placement. Tetris Game Mechanics:

1. The game board is a grid where pieces (tetrominoes) fall from the top.
2. Your goal is to clear lines by filling all cells in a row, which removes that row.
4. The game ends if the pieces stack up to the top of the board.

Here is the recommanded policy to play the game: Keep the board flat and avoid tall stacks.
Prefer filling holes and completing lines. Rotate only when it improves fit.
You should answer with the following format:

Optimal Placement: column [number], row [number], [keep current orientation/rotate left/rotate right/rotate 180 degrees]
The block coordinates is defined as follows:
start from bottom left, start from 1, column defined by leftest unit of the block, row defined by bottom unit of the block.
\end{lstlisting}
\par\noindent\(\longrightarrow\)\par\smallskip

\noindent\textbf{Model response (planner):}
\begin{lstlisting}
Optimal Placement: column 1, row 1, rotate left
\end{lstlisting}
\par\noindent\(\longrightarrow\)\par\smallskip

% Source: base_module_planner_actor_verifier_io.jsonl, line 39; frame 16.
Use the current observation (frame 16) and the planner observation (frame 16).

\noindent\textbf{Build actor-verifier prompt:}
\begin{lstlisting}
<image tokens of frame 16>Analyze this Tetris game state and output the optimal next move according to the planner generated optimal placement plan, then verify whether the plan status. Tetris Game Mechanics:

1. The game board is a grid where pieces (tetrominoes) fall from the top.
2. Your goal is to clear lines by filling all cells in a row, which removes that row.
4. The game ends if the pieces stack up to the top of the board.

Available Actions (Format: move: (action_name_from_list, frame_count) where frame_count is 1-10 and action_name_from_list MUST be one of the following exact strings):
- "no_op": Do nothing for this step.
- "left": Move the current piece one cell to the left.
- "right": Move the current piece one cell to the right.
- "rotate_left": Rotate the current piece 90 degrees counter-clockwise.
- "rotate_right": Rotate the current piece 90 degrees clockwise.
- "soft_drop": Move the current piece one cell down.
- "hard_drop": Instantly drop the current piece to its lowest possible position.

Here is the planner observation and its plan:
<image tokens of frame 16>
Optimal Placement: column 1, row 1, rotate left
The block coordinates is defined as follows:
start from bottom left, start from 1, column defined by leftest unit of the block, row defined by bottom unit of the block.
You should first decribe the current position and orientation of the falling block and output an action to move towards the planned optimal placement.
Then decribe the future position and orientation of the falling block at the next game state.
Finally you need to analyze whether the plan will be in progress, succeeded, failed, or out of date after this action happens.
You should answer with the following format:
Current state: column [number], row [number], orientation [0/1/2/3]
move: (action_name_from_list, frame_count)
Future state: column [number], row [number], orientation [0/1/2/3]
Plan [in progress/succeeded/failed/out of date]
\end{lstlisting}
\par\noindent\(\longrightarrow\)\par\smallskip

\noindent\textbf{Model response (actor-verifier):}
\begin{lstlisting}
Current state: column 5, row 19, orientation 0
move: (rotate_left, 1)
Future state: column 5, row 17, orientation 3
Plan in progress
\end{lstlisting}
\par\noindent\(\longrightarrow\)\par\smallskip
\noindent\textbf{Parse action and verification status:} action \texttt{(rotate\_left, 1)}; normalized action \texttt{rotate\_left}; plan status \texttt{in progress}.
The predicted plan status is \texttt{in progress}. Execute \texttt{(rotate\_left, 1)} and observe frame 17; retain the current plan for the next actor-verifier call.
\par\noindent\(\longrightarrow\)\par\smallskip

\paragraph{Frame 17.}
Observe the image from the Tetris environment.
\begin{center}
\begin{minipage}{\linewidth}
\centering
\includegraphics[width=0.72\linewidth,height=0.24\textheight,keepaspectratio]{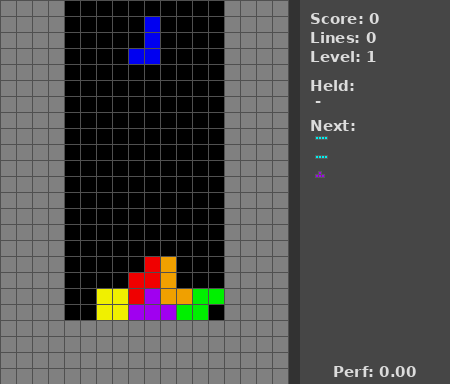}
\captionof*{figure}{frame 17}
\end{minipage}
\end{center}

% Source: base_module_planner_actor_verifier_io.jsonl, line 41; frame 17.
Use the current observation (frame 17) and the planner observation (frame 16).

\noindent\textbf{Build actor-verifier prompt:}
\begin{lstlisting}
<image tokens of frame 17>
...
Here is the planner observation and its plan:
<image tokens of frame 16>
Optimal Placement: column 1, row 1, rotate left
...
\end{lstlisting}
\par\noindent\(\longrightarrow\)\par\smallskip

\noindent\textbf{Model response (actor-verifier):}
\begin{lstlisting}
Current state: column 5, row 17, orientation 3
move: (left, 1)
Future state: column 4, row 16, orientation 3
Plan in progress
\end{lstlisting}
\par\noindent\(\longrightarrow\)\par\smallskip
\noindent\textbf{Parse action and verification status:} action \texttt{(left, 1)}; normalized action \texttt{left}; plan status \texttt{in progress}.
The predicted plan status is \texttt{in progress}. Execute \texttt{(left, 1)} and observe frame 18; retain the current plan for the next actor-verifier call.
\par\noindent\(\longrightarrow\)\par\smallskip

\begin{center}\texttt{...}\end{center}
\noindent\emph{Intermediate calls at frames 18--20 omitted.}
After the intervening actions, observe frame 21.

\paragraph{Frame 21.}
Observe the image from the Tetris environment.
\begin{center}
\begin{minipage}{\linewidth}
\centering
\includegraphics[width=0.72\linewidth,height=0.24\textheight,keepaspectratio]{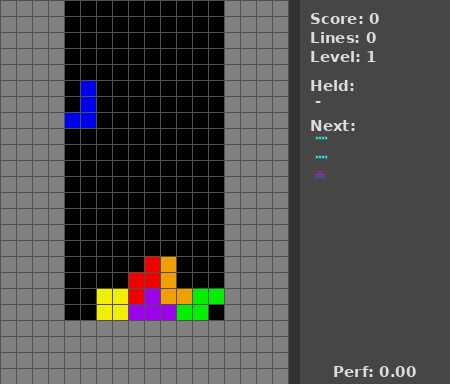}
\captionof*{figure}{frame 21}
\end{minipage}
\end{center}

% Source: base_module_planner_actor_verifier_io.jsonl, line 49; frame 21.
Use the current observation (frame 21) and the planner observation (frame 16).

\noindent\textbf{Build actor-verifier prompt:}
\begin{lstlisting}
<image tokens of frame 21>
...
Here is the planner observation and its plan:
<image tokens of frame 16>
Optimal Placement: column 1, row 1, rotate left
...
\end{lstlisting}
\par\noindent\(\longrightarrow\)\par\smallskip

\noindent\textbf{Model response (actor-verifier):}
\begin{lstlisting}
Current state: column 1, row 13, orientation 3
move: (hard_drop, 1)
Future state: column 1, row 1, orientation 3
Plan succeeded
\end{lstlisting}
\par\noindent\(\longrightarrow\)\par\smallskip
\noindent\textbf{Parse action and verification status:} action \texttt{(hard\_drop, 1)}; normalized action \texttt{hard\_drop}; plan status \texttt{succeeded}.
The predicted plan status is \texttt{succeeded} (completed). Execute \texttt{(hard\_drop, 1)}, observe frame 22, and build a new planner prompt.
\par\noindent\(\longrightarrow\)\par\smallskip

\paragraph{Frame 22.}
Observe the image from the Tetris environment.
\begin{center}
\begin{minipage}{\linewidth}
\centering
\includegraphics[width=0.72\linewidth,height=0.24\textheight,keepaspectratio]{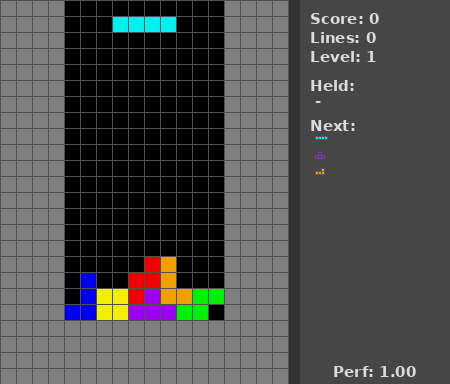}
\captionof*{figure}{frame 22}
\end{minipage}
\end{center}

% Source: base_module_planner_actor_verifier_io.jsonl, line 51; frame 22.

\noindent\textbf{Build planner prompt:}
\begin{lstlisting}
<image tokens of frame 22>
...
\end{lstlisting}
\par\noindent\(\longrightarrow\)\par\smallskip

\noindent\textbf{Model response (planner):}
\begin{lstlisting}
Optimal Placement: column 1, row 2, rotate right
\end{lstlisting}
\par\noindent\(\longrightarrow\)\par\smallskip
\begin{center}\texttt{...}\end{center}

\end{document}